\pdfoutput=1
\documentclass[letterpaper, 10 pt, conference]{ieeeconf}
\usepackage{stfloats}

\usepackage{cuted}
\usepackage{caption}
\usepackage{graphicx}
\usepackage{amsfonts}
\usepackage[T1]{fontenc}
\usepackage{amsmath}
\usepackage{amssymb}
\usepackage{multirow}
\usepackage[table]{xcolor}
\usepackage{cite}
\usepackage{booktabs}
\usepackage{bm}
\usepackage[font=small]{caption}
\usepackage{pifont}
\usepackage{xspace}
\usepackage[hidelinks]{hyperref}

\IEEEoverridecommandlockouts
\newcommand{\method}{R-HDLO\xspace}
\newcommand{\R}{\mathbb{R}}

\newcommand{\at}{\bm{a}_t}
\newcommand{\z}{\bm{z}}
\newcommand{\goal}{\mathcal{G}}
\newcommand{\board}{\mathcal{B}}

\title{\LARGE \bf
R-HDLO: Routing Hoses and Tubing Using Learned Predictive Dynamics for Hollow Deformable Linear Objects}

\begin{document}

\author{
Uksang Yoo$^{1}$,
Shamak Gowda$^{1}$,
Nikhil Jain$^{1}$,
Daehwa Kim$^{2}$,
Shutong Jin$^{1}$,\\
Ziyang Chen$^{1}$,
Holly Dinkel$^{3}$,
Yuki Shirai$^{3}$,
Devesh Jha$^{3}$,
Kris Hauser$^{3}$,
Ken Goldberg$^{1}$
\thanks{
$^{1}$ University of California, Berkeley, USA.
$^{2}$ Carnegie Mellon University, USA.
$^{3}$ Samsung Research America, USA.
}
}
\maketitle
\begin{strip}
    \centering
    \vspace{-1.0 cm}
    \includegraphics[width=\textwidth]{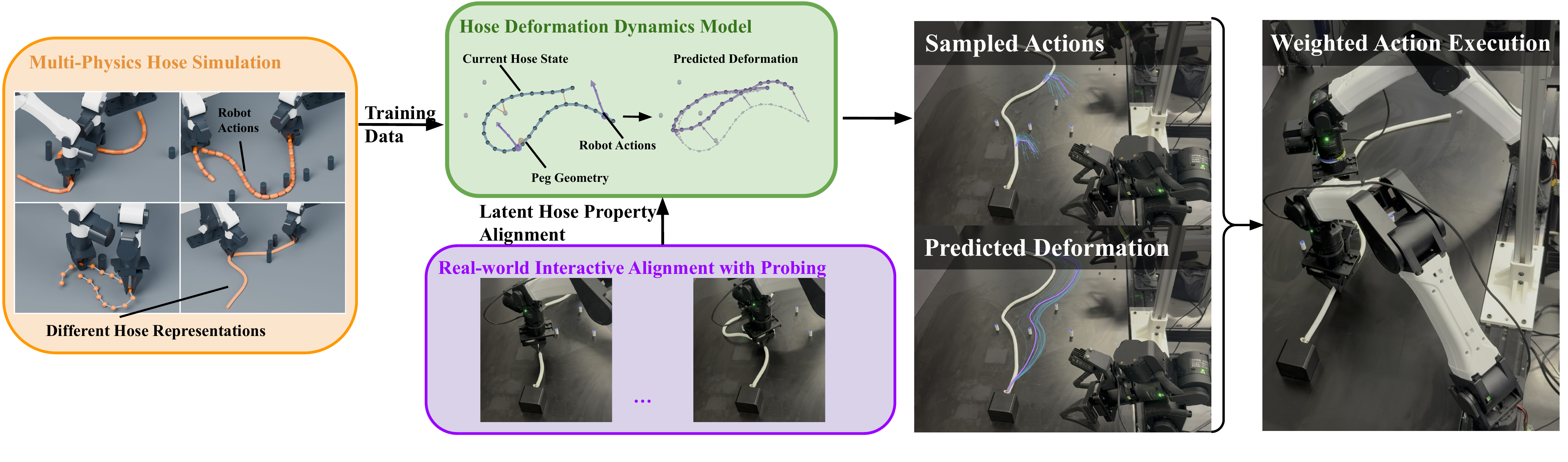}
    \captionof{figure}{
    \textbf{\method{} overview.}
    \method{} learns predictive hose dynamics across heterogeneous physics simulators, adapts a latent mechanics representation from robot interactions, and uses the adapted model for goal-conditioned receding-horizon planning on the physical system.
    }
    \label{fig:front}
\end{strip}
\thispagestyle{empty}
\pagestyle{empty}
\raggedbottom

\begin{abstract}
Routing hoses and tubing requires predicting dynamics for hollow deformable linear objects (HDLOs) that are difficult to capture reliably with any single simulator. We present \method, a framework for goal-conditioned hose routing that learns predictive dynamics across heterogeneous physics formulations and adapts them to previously unseen hoses through interaction. \method trains an object-centric graph dynamics model using data from AVBD, XPBD, articulated capsule-chain, and FEM simulators, then infers and refines a latent mechanics representation from observed hose interactions. Under a matched total training-data budget, multi-physics HDLO training reduces node RMSE across held-out simulation backends by 9.6\% relative to the best single-source model and by up to 16.4\% across single-source models. We integrate the adapted dynamics model with sampling-based model predictive control for closed-loop routing. In simulation, \method achieves 81.3\% routing success across multiple hose mechanics and routing goals, compared with 25.0\% for the best single-source learned model and 20.8\% for the fixed-parameter direct-physics reference. On the physical system, \method achieves 62.5\% average success across two routing goals while enabling replanning in approximately 1.07~s per step, over $280\times$ faster than direct simulation. Additional results and experimental details are available on the project website at \url{https://routing-hose.github.io/}.
\end{abstract}

\section{Introduction}

Routing hoses and tubing around guides and fixtures is a common operation in appliance assembly, automotive manufacturing, and electronics installation. We focus on hollow deformable linear objects (HDLOs), such as hoses and tubing, whose finite diameter, minimum bend radius, and thin-walled construction make buckling and distributed fixture contact particularly important. Unlike rigid objects, hoses can bend, twist, sag, stretch, and contact multiple fixtures simultaneously. Their responses can also vary substantially with bending stiffness, density, friction, wall construction, and corrugation. As a result, a motion that successfully routes one hose may fail on another with nearly identical geometry but different mechanics. Robust routing therefore requires modeling not only the evolving geometry of the hose, but also its initially unknown mechanical behavior. 

A central challenge is that hose mechanics admit many different simulation representations. Different physics engines discretize the same hose using different geometric primitives and model bending, stretching, and contact through different approximations. These choices determine where deformation is resolved, how forces propagate along the object, and what geometry interacts with surrounding fixtures. Consequently, a learned predictor trained from a single simulator can inherit the geometric and dynamical biases of that particular formulation. Explicitly matching a physical hose to simulation is also difficult: system identification requires first selecting a physics model and solver and then estimating the continuous material and contact parameters specific to that model.

Our key insight is that routing does not require recovering the \emph{true} simulator-specific parameters of a hose. Instead, the robot needs a representation of mechanics, inferred from how the hose responds to interaction, that predicts the consequences of candidate actions for planning. We further ask whether such a representation can be learned across substantially different physics formulations, rather than being tied to a single simulator. By pooling interaction data generated from multiple simulation models and adapting the resulting prior using observations of the current hose, we aim to capture mechanical behavior that is useful for control while reducing dependence on any specific simulator representation.

We present \method{}, shown in Fig.~\ref{fig:front}, a framework for learning predictive hose dynamics across physics models and adapting them through interaction. We first construct a \emph{multi-physics simulation} pipeline spanning four simulation backends: Newton AVBD~\cite{newtonphysics2024,giles2025augmented}, a PhysX~\cite{nvidia_physx} capsule-chain model, Newton XPBD~\cite{macklin2016xpbd}, and Genesis FEM~\cite{genesis2026genesisworld}. These backends use different native hose geometries and deformation and contact models, but export their states through a shared object-centric representation. This allows a single dynamics model to learn from multiple approximations of hose mechanics rather than from one simulator alone.

Given this shared prior, \method adapts to the mechanics of a particular hose through interaction. The learned forward model predicts the hose centerline after a bimanual manipulation action and is conditioned on a latent mechanics code. The latent is initialized from probing interactions and subsequently refined directly from observed state transitions. In this way, the model can adapt its predictions online without explicitly estimating a simulator-specific vector of material, friction, or contact parameters.

We design the learned dynamics model for planning rather than only for one-step prediction. Because model rollouts can be evaluated efficiently in large batches, we use them within Model Predictive Path Integral control (MPPI)~\cite{williams2016mppi} to score many candidate action sequences in parallel. Task objectives are defined independently of the learned dynamics as costs over predicted hose configurations. The dynamics model predicts how the hose will deform, while the planner evaluates whether that outcome advances the routing task. At each control step, MPPI evaluates candidate sequences under the currently inferred hose mechanics, executes the first action, observes the resulting configuration, and replans. Since planning queries the learned predictor rather than the original simulator, the same control loop can operate on real robot observations at deployment time.

We study \method on contact-rich hose-routing tasks specified by a board--goal pair. The board defines the fixture geometry and routing pegs, while the goal specifies a target hose centerline together with required peg sides and crossings. These task constraints are evaluated outside the learned dynamics model and combined with execution costs during planning. This separation allows the same learned predictor to be reused across different routing layouts and goals.

This paper makes three main contributions:
\begin{enumerate}
    \item a \textbf{common multi-physics learning pipeline for hoses and tubing} spanning four simulation backends with different native geometric and mechanical representations, together with controlled comparisons between single-source and pooled dynamics models under a matched total training-data budget and on an evaluation partition covering all four backends;

    \item a \textbf{mechanics-conditioned neural dynamics model} that learns a shared prior across physics formulations, initializes an object-specific latent representation from probing interactions, and refines that latent online from subsequent observations, with physical experiments measuring the effect of interaction conditioning and latent refinement on prediction accuracy; and

    \item a \textbf{model-predictive hose-routing framework} that uses batched learned-dynamics rollouts within MPPI and separates task objectives from dynamics prediction, together with a task-level evaluation comparing four single-source learned models, a multi-physics learned model, and fixed-parameter AVBD rollouts as an additional simulation reference.
\end{enumerate}

\section{Related Work}
\method builds on DLO simulation, learned dynamics and mechanical adaptation, and model-based planning for deformable-object manipulation. Unlike approaches tied to a single simulator or fixed mechanics, we learn predictive dynamics across heterogeneous physical models and adapt them through interaction.

\subsection{Simulation of Hoses and Deformable Linear Objects}

Deformable-object manipulation requires models of large deformation, distributed contact, and material-dependent behavior~\cite{kroemer2021review,yoo2024ropotter}. Position-based methods provide efficient compliant dynamics~\cite{macklin2016xpbd,macklin2019smallsteps}, while finite-element and barrier-contact methods offer alternative fidelity and robustness trade-offs~\cite{li2020ipc}. General-purpose simulators such as MuJoCo~\cite{todorov2012mujoco} and Newton~\cite{newtonphysics2024}, together with benchmarks such as SoftGym~\cite{lin2020softgym}, support simulation-based robot learning for deformable objects and soft robots~\cite{yoo2023zeroshot}.

Hose manipulation additionally depends on construction, buckling, and contact mechanics. Prior work studies learned hose transport in simulation and reality~\cite{lopezguede2018physicalhose}, insertion strategies that reduce friction and buckling~\cite{takesue2021hose}, and tactile and visual manipulation of medical hoses~\cite{govoni2025medicalhoses}. In contrast, our focus is the effect of the simulator itself: different discretizations and contact models can induce different dynamics even for similar hose geometries. \method therefore trains a shared predictor from four physics backends mapped into a common object-centric representation rather than treating one simulator as ground truth.

\subsection{Learned Dynamics and Mechanical Property Adaptation}

Graph neural networks provide a natural representation for physical systems~\cite{battaglia2018relational} and have been used for learned particle and mesh dynamics~\cite{sanchez2020gns}, including manipulation of deformable objects and fluids~\cite{li2019dpinets}, cloth~\cite{lin2021vcd}, and elasto-plastic materials~\cite{shi2022robocraft}. Prior work also studies when learned deformable dynamics can be trusted for planning~\cite{mitrano2021trust}.

Mechanical variation is commonly addressed through domain randomization~\cite{peng2018dynamics}, explicit system identification~\cite{chebotar2019closing}, or latent adaptation from interaction~\cite{kumar2021rma,lee2020learning}. \method follows the latter idea for forward prediction: probing interactions infer a mechanics latent that is refined online from observed transitions. Unlike parameter identification within a fixed simulator, \method{}'s latent need not correspond to explicit physical parameters, and its prior is learned across multiple simulation formulations with different discretizations, contact models, and deformation approximations.

\subsection{Planning and Control for Hose and DLO Manipulation}

Prior DLO manipulation methods use self-supervised learning and imitation~\cite{nair2017rope}, dense visual descriptors~\cite{sundaresan2020descriptors}, learned state estimation~\cite{yan2020dlo,sundaresan2023handloom}, and deformation models for shape control~\cite{yu2022shapecontrol,jin2022global,zhang2024particle, zhao2025dymo}. Other work addresses knot untangling~\cite{grannen2020hulk,sundaresan2021untangling,viswanath2021disentangling}, dynamic cable manipulation~\cite{lim2022real2sim2real,chi2022irp}, tactile cable manipulation and routing~\cite{she2021cable,wilson2023cablerouting}, hierarchical routing policies~\cite{luo2024cablerouting}, industrial harnessing~\cite{jiang2024harnessing}, and deformable assembly~\cite{gasket2024}.

\method instead performs model-based planning with an interaction-adapted forward model. Learned-dynamics MPC has been widely studied in model-based reinforcement learning~\cite{nagabandi2018neural,chua2018pets,hafner2020dreamer} and visual foresight~\cite{finn2017deepvisual,ebert2018visualforesight}. We use sampling-based MPPI~\cite{williams2016mppi,williams2017information}, related to CEM~\cite{rubinstein2004cem}, to evaluate bimanual action sequences through the learned hose dynamics. Task costs are kept separate from dynamics prediction, allowing the same adapted model to support multiple routing goals without querying a simulator during deployment.

\begin{figure}[!t]
    \centering
    \includegraphics[width=\linewidth]{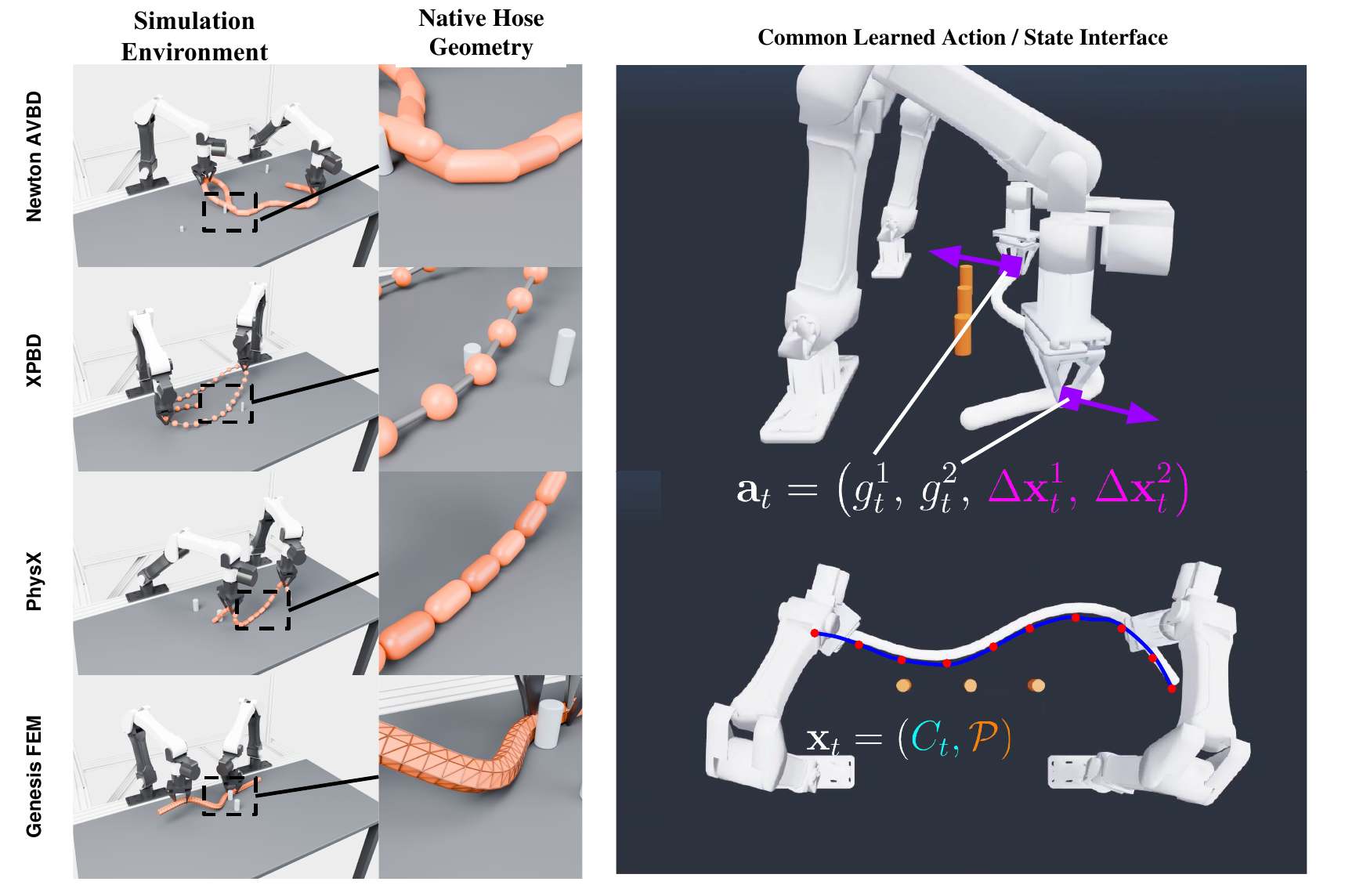}
    \caption{\textbf{Different native hose geometries used for training.} The left panels contrast the backend-specific hose discretizations; the right panel shows the common action/state representation exported for learning. Training data span four backends: Newton AVBD~\cite{newtonphysics2024}, PhysX~\cite{nvidia_physx}, XPBD~\cite{macklin2016xpbd}, and Genesis FEM~\cite{genesis2026genesisworld}.}
    \label{fig:simulation}
\end{figure}

\section{Problem Formulation}

A routing task is a pair $(\board,\goal)$. The board $\board$ contains the table and $P$ cylindrical pegs, while the goal $\goal$ specifies a target hose centerline, required peg sides and crossing directions, and, for self-crossing tasks, over--under ordering. The robot is bimanual with parallel-jaw grippers, and hose mechanics are unknown before interaction. Depending on the task, either one end is fixture-held or both ends are free.

We separate each simulator's native discretization from the representation used for learning. Each settled hose state is converted to an ordered set of material stations sampled approximately uniformly in arc length,
\begin{equation}
C_t=\{\bm p_{t,i}\}_{i=1}^{N}, \qquad \bm p_{t,i}\in\R^3,
\end{equation}
where $N$ varies with hose length and sampling resolution. The RGB-D tracker produces the same ordered centerline representation on hardware, with the first station corresponding to the fixed end when applicable. Because the dynamics model operates on graphs, it naturally supports variable-length centerlines while each simulator retains its native geometry and resolution.

Transitions begin and end at settled configurations. Figure~\ref{fig:simulation} contrasts the native hose representations of the four backends, whose different discretizations, deformation models, and contact geometries can produce different responses from similar centerlines. Exporting these states through a common centerline representation makes the heterogeneous transitions compatible for learning.

\section{Method}

\method{} learns a shared predictive model of hose dynamics from heterogeneous physics simulators, then adapts this model to the mechanics of a previously unseen hose using observed robot interactions. The adapted model is used within goal-conditioned receding-horizon planning, allowing the same learned dynamics representation to support different hose mechanics, routing geometries, and task objectives.

\subsection{Multi-Physics Data Generation}
We generate training data across four physics backends, with each simulated world sampling hose properties, initial shape, boundary condition, peg layout, and simulator-specific contact and solver parameters. Hose variation includes length, radius, density, bending and stretch stiffness, damping, and friction, while initial configurations span straight, curved, periodic, and randomly parameterized shapes.

The four backends provide distinct physical approximations of hose mechanics. The Newton AVBD backend represents the hose as a chain of rigid capsules connected by compliant joints, the XPBD backend uses particles with compliant distance and bending constraints, the PhysX backend represents the hose as a reduced-coordinate articulation of rigid capsule links, and the Genesis backend uses a tetrahedral finite-element representation with material stiffness parameterized from beam theory and contact handled using IPC~\cite{li2020ipc}. All backends sample material and scene parameters from a shared distribution while retaining their native discretization, deformation, and contact formulations.

Interactions use the same object-centric manipulation primitive across backends. Two locations along the hose are grasped kinematically and moved through three Cartesian waypoints sampled from planar drags, lifting motions, and peg-wrap behaviors. Each backend exports the same transition representation consisting of the pre- and post-action centerlines, object-centric action, obstacle geometry, material parameters, and validity information.

\subsection{Object-Centric Bimanual Action}

Manipulation is parameterized relative to the hose rather than a specific robot embodiment. For each gripper $q\in\{1,2\}$, an action specifies a normalized grasp location $g_t^q\in[0,1]$ and three incremental Cartesian waypoint displacements $\Delta\bm X_t^q\in\R^{3\times3}$:
\begin{equation}
\at =
\left[
g_t^1,\,
g_t^2,\,
\operatorname{vec}(\Delta\bm X_t^1)^\top,\,
\operatorname{vec}(\Delta\bm X_t^2)^\top
\right]^\top
\in \mathbb{R}^{20}.
\end{equation}
Because the grippers are interchangeable, we canonicalize the action by enforcing $g_t^1\le g_t^2$. Cartesian displacements are normalized, with zero displacement representing a stationary gripper.

\subsection{Mechanics-Conditioned Dynamics Model}
\label{sec:model}

\begin{figure}[!t]
    \centering
    \includegraphics[width=\linewidth]{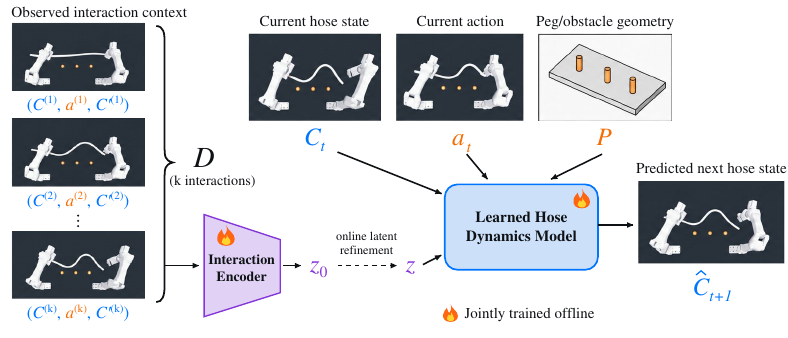}
    \caption{\textbf{Mechanics-conditioned prediction.} An interaction encoder initializes the mechanics latent, which conditions the next-centerline prediction together with the current state and action. At deployment, network weights are frozen and only the latent is refined.}
    \label{fig:dynamics}
\end{figure}

The dynamics model predicts the next settled hose centerline as
\begin{equation}
\hat C_{t+1}
=
C_t+\bm b(C_t,\at)
+\bm r_\theta(C_t,\at,\mathcal P,\z),
\label{eq:dynamics}
\end{equation}
where $\mathcal P$ denotes nearby oriented obstacle points, $\z$ is a latent mechanics code, $\bm b$ is an analytic kinematic base, and $\bm r_\theta$ is a graph neural network predicting residual node displacements. Inputs are normalized and centered on the hose centroid.

The graph contains hose and nearby obstacle-surface nodes. Node features encode local geometry, arc position, grasp-relative action information, and $\z$. Typed edges encode hose connectivity, self-contact, and obstacle proximity, while coarse chain edges propagate information along the hose. A message-passing network combines these features with global context $(\z,\at)$ and decodes residual node displacements. The base $\bm b$ captures motion induced directly by the commanded grasps.

\paragraph{Training}
We train four single-source models and one multi-physics model using the same architecture, optimization procedure, and total number of training interactions. Single-source models draw all training data from one backend, whereas the multi-physics model uses a balanced mixture with one quarter from each backend within each material group. Interactions are split into context and prediction targets, and models minimize a robust loss on post-action centerline positions with train/test splits separated by material group.

\begin{figure}[!t]
    \centering
        \includegraphics[width=\linewidth]{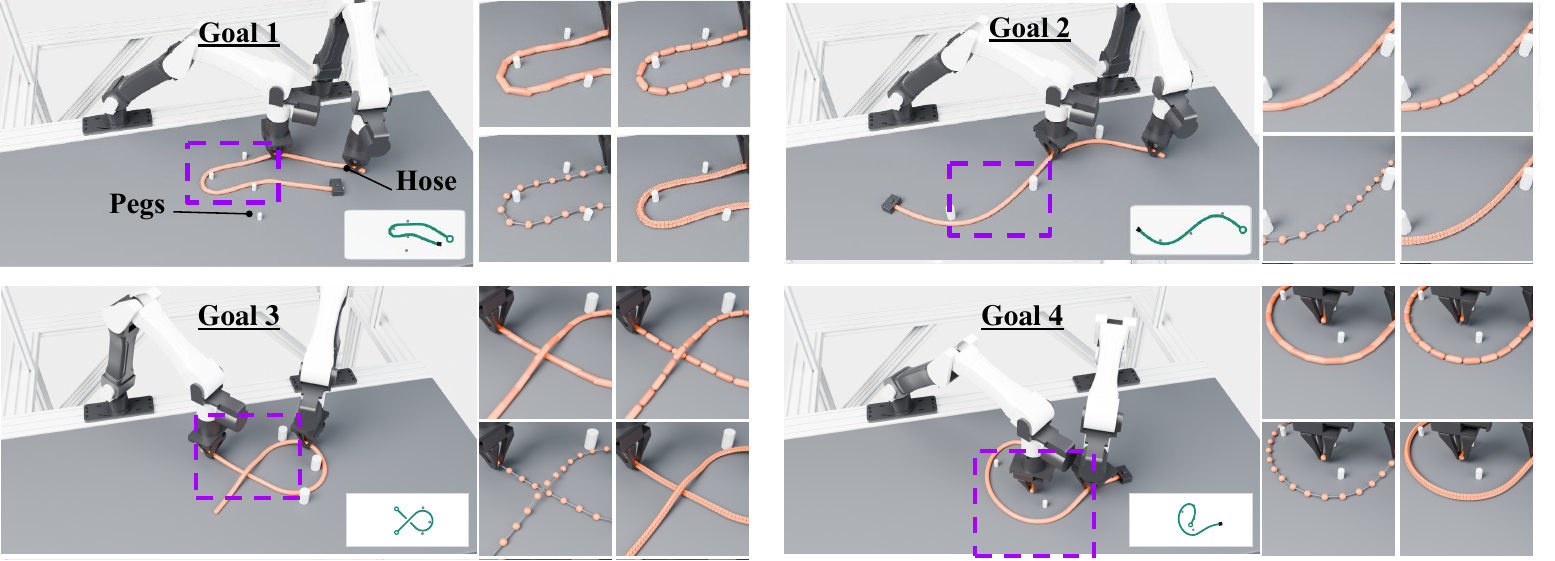}
    \caption{\textbf{Simulation Experiments.} Two robot arms manipulate hoses around the pegs in four different goal configurations with four different physics simulation environments. }
    \label{fig:sim_experiments}
\end{figure}

\subsection{Interaction-Based Mechanics Adaptation}

\paragraph{Interaction encoder}
The dynamics model is conditioned on a mechanics code inferred from previous interactions. Let
\begin{equation}
\mathcal D
=
\{(C^{(j)},\bm a^{(j)},C'^{(j)})\}_{j=1}^{k}
\end{equation}
denote the unordered interaction context.

Each transition is canonicalized by centering the hose, aligning its principal axis in the table plane, and reflecting configurations with negative signed polyline area. Waypoint displacements are transformed into the same frame. For each interaction, a per-node MLP embeds position and displacement, arc coordinate, grasp-relative arc offsets, and locally weighted commanded waypoint paths. Masked mean and max pooling over hose nodes are combined with an action embedding, then mean-pooled across interactions to obtain
\begin{equation}
\z_0=g_\phi(\mathcal D).
\end{equation}
The encoder is permutation invariant over interactions and is trained jointly with the dynamics model through the prediction loss.

\paragraph{Probing and online refinement}
Before routing, the robot performs six probing interactions using two fixed interior grasp locations. The moving arm alternates, with each action sampled from a fixed probing-action distribution.

During deployment, network parameters remain fixed and only $\z$ is adapted. Given $\mathcal D$, we optimize
\begin{equation}
\z^\star =
\arg\min_{\z}
\frac{1}{|\mathcal D|}
\sum_{j=1}^{|\mathcal D|}
\left\|
\hat C'^{(j)}(\z) - C'^{(j)}
\right\|_F^2
+
\lambda_z
\left\|
\z-\z_0
\right\|_2^2,
\label{eq:refine}
\end{equation}
where $\lambda_z$ regularizes the adapted code toward the encoder initialization $\z_0$. We optimize Eq.~\eqref{eq:refine} using Adam and exclude transitions with invalid execution or excessive gripper tracking error.

To suppress action-independent drift, planning and latent refinement use an anchored predictor. Defining
\[
\Delta_\theta(C_t,\at,\mathcal P,\z)
=
\bm b(C_t,\at)+\bm r_\theta(C_t,\at,\mathcal P,\z),
\]
we compute
\begin{equation}
\hat C_{t+1}
=
C_t
+
\Delta_\theta(C_t,\at,\mathcal P,\z)
-
\Delta_\theta(C_t,\bm a_t^{0},\mathcal P,\z),
\label{eq:anchored_prediction}
\end{equation}
where $\bm a_t^{0}$ has the same grasp locations as $\at$ but zero motion. The subtraction removes action-independent predicted displacement. When one hose end is fixture-held, its endpoint is fixed in every predicted state.

\subsection{Goal-Conditioned Receding-Horizon Planning}
\label{sec:planning}

The learned dynamics model predicts hose motion independently of the task objective. A goal $\goal$ consists of a reference centerline and a \emph{peg contract} specifying the required side, crossing direction, and arc location at each relevant peg. These constraints are ordered along the hose to define routing stages.

We define a task cost
\begin{equation}
J_{\goal}(C)
=
\sum_i \lambda_i e_i(C),
\label{eq:cost}
\end{equation}
where the error terms include mean, maximum, and free-tip deviation from the reference centerline, peg-side and winding violations, and, for self-crossing goals, crossing position, clearance, ordering, and tangent mismatch. During intermediate stages, additional frontier and retention terms encourage progress around the active peg while preserving previously satisfied constraints. All $\lambda_i$ are fixed cost hyperparameters. Routing stages are updated only from observed settled configurations and regress if a previously satisfied peg constraint is lost.

\begin{table}[!t]
\centering
\caption{Hose deformation dynamics prediction in simulation. Lower node RMSE and higher cosine similarity are better. All models use the same total number of training interactions.}
\label{tab:alignment_summary}
\scriptsize
\setlength{\tabcolsep}{2.5pt}
\begin{tabular}{@{}lccc@{}}
\toprule
Training data & Node RMSE & Tangent & Displacement \\
& [cm] $\downarrow$ & cosine $\uparrow$ & cosine $\uparrow$ \\
\midrule
AVBD only & $8.273\pm3.659$ & $0.685\pm0.230$ & $0.472\pm0.161$ \\
PhysX only & $8.532\pm3.818$ & $0.685\pm0.232$ & $0.437\pm0.172$ \\
XPBD only & $8.931\pm3.714$ & $0.635\pm0.254$ & $0.396\pm0.153$ \\
FEM only & $8.942\pm4.057$ & $0.688\pm0.231$ & $0.409\pm0.153$ \\
\method{} & $\mathbf{7.477}\pm3.606$ & $\mathbf{0.714}\pm0.227$ & $\mathbf{0.524}\pm0.158$ \\
\bottomrule
\end{tabular}
\end{table}

\paragraph{Learned-model MPPI}
At each control step, MPPI samples bimanual action sequences and rolls them out through the learned dynamics model with the current mechanics code fixed. For candidate sequence $\bm A^{(k)}$,
\begin{equation}
\begin{aligned}
J(\bm A^{(k)})
&=
\sum_{h=1}^{H}
\gamma_h
J_{\goal}\!\left(\hat C_h^{(k)}\right), \\
w_k
&\propto
\exp\!\left(
-\frac{J(\bm A^{(k)})-J_{\min}}
{\lambda_{\rm MPPI}}
\right).
\end{aligned}
\label{eq:mppi}
\end{equation}
where $H$ is the planning horizon, $\gamma_h$ are temporal weights, and $\lambda_{\rm MPPI}$ is the MPPI temperature.

Candidates that violate geometric feasibility constraints are rejected. The proposal distribution combines perturbations of the previous solution with goal-directed proposals, and weighted updates are computed only among candidates sharing the same discrete grasp configuration. The controller executes the first action of the selected sequence, observes the settled hose, updates the mechanics code, and replans. The learned-model planner does not query a simulator during execution.

\begin{figure}[!t]
    \centering
        \includegraphics[width=\linewidth]{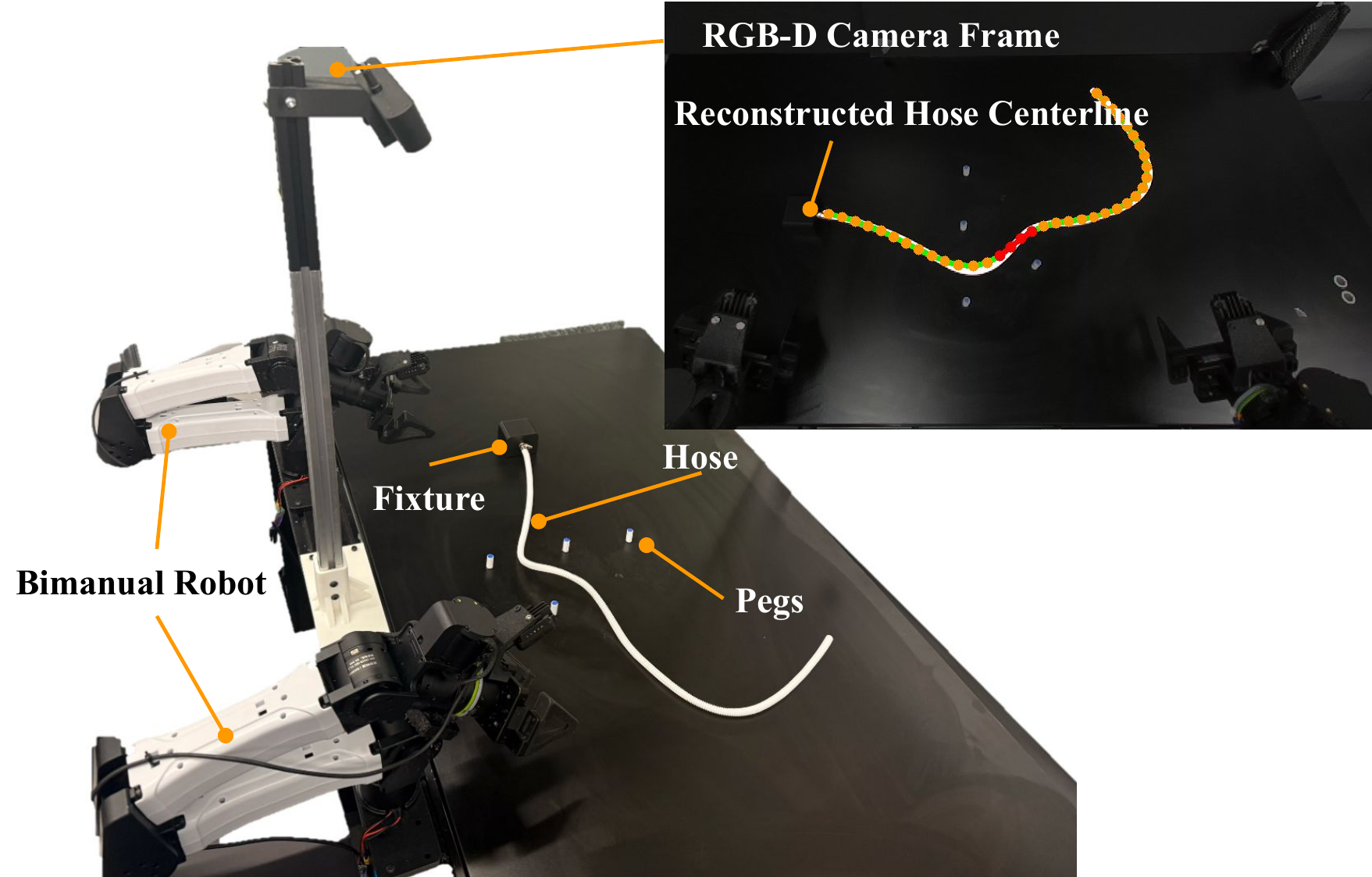}
    \caption{\textbf{Physical routing setup.} Two robot arms manipulate a hose around board pegs. A calibrated RGB-D camera supplies the ordered centerline; one hose end remains fixed.}
    \label{fig:setup}
\end{figure}
\begin{table}[!t]
\centering
\caption{Real-world hose prediction on 10 sessions and 99 held-out transitions. Values are displacement RMS in cm. Lower is better. Adaptation uses only preceding context. The linear baseline is trained on the other nine sessions.}
\label{tab:real_system}
\small
\begin{tabular}{@{}lc@{}}
\toprule
Prediction method & RMS [cm] \\
\midrule
Without interaction conditioning & 5.280 \\
Interaction conditioning & 4.973 \\
Cross-session linear action map & 5.720 \\
\midrule
\method{} latent refinement & \textbf{4.879} \\
\bottomrule
\end{tabular}
\end{table}

\paragraph{Execution}
Each executed action drives both grippers synchronously through their three waypoints. In the real world, a calibrated RGB-D tracker based on TrackDLO~\cite{xiang2023trackdlo} estimates the physical hose centerline after each synchronous bimanual action. The controller waits for a settled observation, reconstructs the executed action, and refines $\z$ when the resulting transition passes the validity checks.

An episode is considered successful only when the target geometry and all peg-side, crossing, and over--under constraints are satisfied in all five released observations. Episodes terminate on success or after 30 executed actions.

\begin{figure*}[!t]
    \centering
    \includegraphics[width=\textwidth]{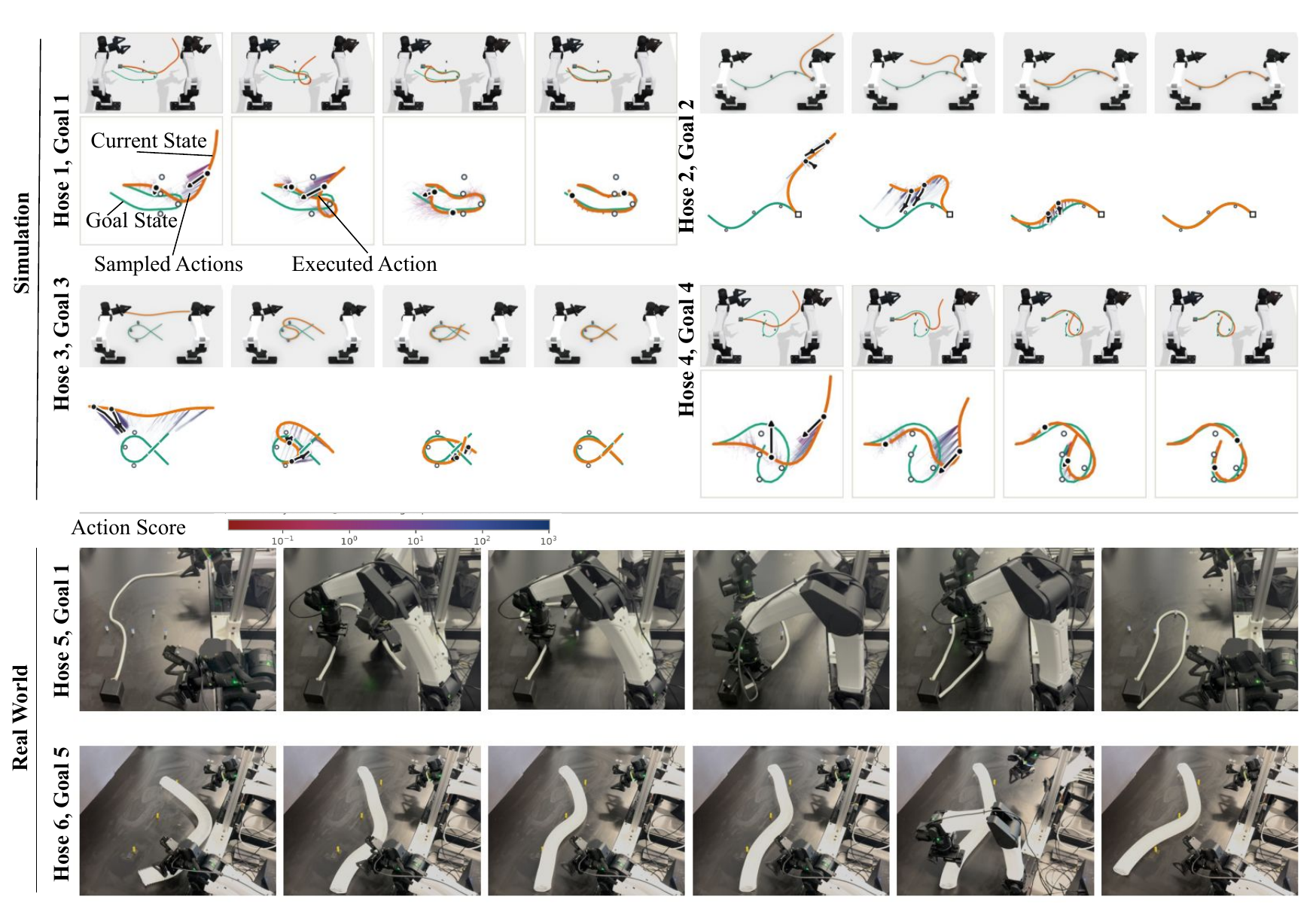}
    \caption{\textbf{Qualitative routing progression.} Simulation views and candidate-action panels (top) and real-world rollout frames (bottom) illustrate successive interactions. Quantitative outcomes are reported separately in Table~\ref{tab:mppi_routing}.}
    \label{fig:tasks}
\end{figure*}

\section{Experiments}
\label{sec:results}

We evaluate \method on cross-simulator dynamics prediction, interaction-based adaptation to physical hoses, and closed-loop routing in simulation and on the physical system in Fig.~\ref{fig:setup}. Prediction results are reported in Tables~\ref{tab:alignment_summary} and~\ref{tab:real_system}, and routing results in Table~\ref{tab:mppi_routing}. Figure~\ref{fig:tasks} shows representative rollouts.

\subsection{Prediction Across Simulation Backends}

We compare four single-source dynamics models, trained respectively on AVBD, PhysX, XPBD, and FEM data, with the multi-physics model. All models use the same architecture, optimizer, update budget, causal context protocol, and total number of training interactions described in Sec.~\ref{sec:model}. Each single-source model receives its entire training budget from one backend, whereas the multi-physics model receives a balanced mixture containing one quarter of the examples from each backend within each material group. This comparison therefore holds the total amount of training data fixed while varying the diversity of physics sources. All models are evaluated using the same held-out partition spanning all four physics backends and a fixed checkpoint for each model.

As shown in Table~\ref{tab:alignment_summary}, the multi-physics model achieves the lowest aggregate node RMSE, reducing error by 9.6\% relative to the best single-source model and by up to 16.4\% relative to the individual single-source models. It also achieves the highest tangent and displacement-direction cosine similarity. Because the total training exposure is matched across models, these improvements cannot be attributed simply to a larger training set. Instead, the results indicate that pooling transitions generated by heterogeneous physical approximations produces a predictive representation that is more robust across the represented simulator families.

\subsection{Interaction Adaptation on Physical Hoses}

We evaluate adaptation using held-out physical interactions, with only preceding interactions available as context. Table~\ref{tab:real_system} shows that interaction conditioning and latent refinement reduce displacement RMS by 7.6\% relative to the unconditioned model and by 14.7\% relative to the cross-session linear baseline. The results suggest that observed interactions provide useful information about hose mechanics beyond the current geometry alone.

\subsection{Closed-Loop Routing}

We evaluate four routing goals in simulation (Fig.~\ref{fig:sim_experiments}): four-peg routing (G1), an alternating three-peg weave (G2), a free-ended figure-eight with an over-under self-crossing (G3), and a looped peg-winding configuration (G4). Together, these tasks span substantially different routing geometries, hose mechanics, contact patterns, and initial configurations. For physical evaluation, we use a real-world instantiation of G1 based on the measured peg locations of the physical board and an additional hardware-specific goal (G5). The physical goals preserve the routing and contact constraints of the simulated tasks while accounting for the robot workspace and available hose lengths. We compare \method with four single-source dynamics models trained on AVBD, PhysX, XPBD, and FEM data, respectively, all using the same closed-loop MPPI planner. This isolates the effect of the predictive dynamics model within a common planning framework. In simulation, we additionally evaluate fixed-parameter AVBD rollouts as a direct-physics reference.

\begin{table*}
\captionof{table}{
Closed-loop hose routing with MPPI, grouped by goal.
Simulation rows aggregate across hoses S1 to S4 for each goal, and real-world rows aggregate across two hoses with 12 trials per learned model per physical goal.
Entries report success rate and mean final normalized routing cost.
The direct AVBD reference is evaluated only in simulation due to its prohibitively long replanning time.
}
\label{tab:mppi_routing}
\small
\setlength{\tabcolsep}{3pt}
\renewcommand{\arraystretch}{1.08}

\begin{tabular*}{\textwidth}{@{\extracolsep{\fill}}lcccccc@{}}
\toprule
& Direct AVBD & AVBD & PhysX & XPBD & FEM & \method{} \\
Goal & reference & learned & learned & learned & learned & multi-physics \\
\midrule

Sim. G1 & 33.3\% / 12.802 & 0.0\% / 10.220 & 0.0\% / 6.136 & 0.0\% / 33.052 & 0.0\% / 12.088 & \textbf{83.3\%} / \textbf{1.054} \\
Sim. G2 & 0.0\% / 14.215 & 0.0\% / 6.330 & 33.3\% / 11.240 & 0.0\% / 47.304 & 0.0\% / 36.836 & \textbf{100.0\%} / \textbf{0.143} \\
Sim. G3 & 0.0\% / 9.850 & 0.0\% / 4.148 & 0.0\% / 20.794 & 33.3\% / 6.343 & 33.3\% / 8.410 & \textbf{66.7\%} / \textbf{0.870} \\
Sim. G4 & 50.0\% / 7.120 & 25.0\% / 8.940 & 41.7\% / 5.230 & 16.7\% / 9.112 & 66.7\% / 3.810 & \textbf{75.0\%} / \textbf{0.790} \\
Sim. avg. & 20.8\% / 10.997 & 6.3\% / 7.410 & 18.8\% / 10.850 & 12.5\% / 23.953 & 25.0\% / 15.286 & \textbf{81.3\%} / \textbf{0.714} \\

\addlinespace[2pt]

Real G1 & N/A & 0.0\% / 14.120 & 0.0\% / 8.450 & 0.0\% / 29.110 & 0.0\% / 15.330 & \textbf{25.0\%} / \textbf{3.820} \\
Real G5 & N/A & 50.0\% / 8.400 & 100.0\% / 6.120 & 0.0\% / 38.400 & 100.0\% / 5.850 & \textbf{100.0\%} / \textbf{0.310} \\
Real avg. & N/A & 25.0\% / 11.260 & 50.0\% / 7.285 & 0.0\% / 33.755 & 50.0\% / 10.590 & \textbf{62.5\%} / \textbf{2.065} \\

\addlinespace[2pt]

Plan time [s] & 302.6 & 1.06 & 1.05 & 1.02 & 1.05 & \textbf{1.07} \\

\bottomrule
\end{tabular*}
\end{table*}

As shown in Table~\ref{tab:mppi_routing}, \method achieves 81.3\% average routing success in simulation, compared with 25.0\% for the strongest single-source learned model and 20.8\% for the fixed-parameter direct-physics reference, corresponding to improvements of 56.3 and 60.5 percentage points, respectively. \method also attains the lowest mean final routing cost, 0.714, compared with 15.286 for the strongest single-source model by success rate. Because all learned models use the same planner, these task-level differences indicate that training across heterogeneous physics formulations produces a more effective predictive model for closed-loop control than training on any single simulator source.

On the physical system, \method achieves 62.5\% average success across G1 and G5, compared with 50.0\% for the strongest single-source learned baselines. Notably, \method is the only evaluated learned model to achieve nonzero success on physical G1, reaching 25.0\% while all four single-source models fail, and achieves 100\% success on G5. Together with the physical prediction results, these experiments demonstrate that the multi-physics prior can be adapted from interaction and used for closed-loop planning on previously unseen physical hoses. Learned-model MPPI requires approximately 1.07~s per replanning step, compared with 302.6~s for direct AVBD rollouts in simulation, yielding over $280\times$ faster candidate evaluation and making large-batch receding-horizon planning practical during execution.

\section{Conclusion}

We present \method, a framework for goal-conditioned hose routing that learns predictive dynamics across heterogeneous physics formulations, adapts to previously unseen hose mechanics through interaction, and uses the resulting model for receding-horizon planning. Across four simulation backends, multi-physics training reduces mean node RMSE by 9.6\% relative to the strongest single-source model while improving local-shape and displacement-direction prediction. On physical hoses, interaction conditioning and online latent refinement reduce displacement RMS from 5.280 to 4.879~cm.

These predictive gains translate to closed-loop manipulation. In simulation, \method achieves 81.3\% routing success across multiple hose mechanics and routing goals, compared with 25.0\% for the strongest single-source learned model and 20.8\% for the fixed-parameter direct-physics reference. On the physical system, \method achieves 62.5\% average success across two routing goals. The learned dynamics model also enables replanning in approximately 1.07~s per step, over $280\times$ faster than direct physics, making large-batch sampling with MPPI practical during execution.

\textbf{Limitations.}
Our experiments focus on quasi-static hose manipulation in which actions begin and end at settled configurations, and the current system relies on an RGB-D estimate of the hose centerline rather than richer contact sensing. Mechanics adaptation also requires an initial sequence of six probing interactions before routing. While the simulation evaluation spans multiple mechanics and routing goals, the physical routing experiments are limited to two hoses and two goal configurations, and therefore do not establish robustness across the full range of hose constructions, environments, and task geometries encountered in practice.

More broadly, our results suggest that deformable-object control need not rely on identifying a single simulator or explicitly recovering its physical parameters. Instead, predictive representations learned across diverse physics models can provide a transferable prior that is refined from interaction for the object at hand. Our current physical evaluation focuses on hoses and tubing, although the representation is designed to extend to other deformable linear objects such as cables. Building on this, future work will incorporate richer tactile and force observations for mechanics adaptation, reduce the need for dedicated probing, and extend the framework to longer-horizon routing, insertion, and deformable assembly tasks.

\bibliographystyle{IEEEtran}
\bibliography{abbreviations,references} 

\end{document}